\documentclass[conference]{IEEEtran}
\usepackage{times}
\usepackage{graphicx}
\usepackage{booktabs}
\usepackage{amsmath,amssymb}

\usepackage[numbers]{natbib}
\usepackage{capt-of}
\usepackage{multicol}
\usepackage[bookmarks=true]{hyperref}

\hypersetup{
  pdfauthor={Chongxi Meng, Da Zhao, Liang Shan, Yifei Zhao, Minghao Zeng, Qingkai Yang, Tin Lun Lam, Zhipeng Wang, Bin He},
  pdfinfo={Figure1AtlasCredit={Electric Atlas front view adapted from three photographs by Damian B Oh (2026), Wikimedia Commons. Background removed, pose reconstructed and exposure matched. Photographs and adapted cutout: CC BY-SA 4.0, https://creativecommons.org/licenses/by-sa/4.0/. Sources: https://commons.wikimedia.org/wiki/File:Boston\_Dynamics\_Atlas\_(1).jpg, https://commons.wikimedia.org/wiki/File:Boston\_Dynamics\_Atlas\_(2).jpg, https://commons.wikimedia.org/wiki/File:Boston\_Dynamics\_Atlas\_(3).jpg}},
  pdftitle={Co-Retargeting Body and Motion for Modular Robots from Cross-Morphology Demonstrations}
}

\begin{document}

% paper title
\title{Co-Retargeting Body and Motion for Modular Robots from Cross-Morphology Demonstrations}

% Authors and affiliations for the arXiv preprint.
\author{%
  \IEEEauthorblockN{Chongxi Meng\textsuperscript{1}, Da Zhao\textsuperscript{2}, Liang Shan\textsuperscript{1},
    Yifei Zhao\textsuperscript{1}, Minghao Zeng\textsuperscript{1},\\
    Qingkai Yang\textsuperscript{3}, Tin Lun Lam\textsuperscript{4},
    Zhipeng Wang\textsuperscript{1,*}, Bin He\textsuperscript{1}}
  \IEEEauthorblockA{\small\textsuperscript{1}\,Shanghai Research Institute for Intelligent Autonomous Systems, Tongji University\\
    \small\textsuperscript{2}\,The Chinese University of Hong Kong\quad
    \textsuperscript{3}\,Beijing Institute of Technology\quad
    \textsuperscript{4}\,The Chinese University of Hong Kong, Shenzhen\\
    \small\textsuperscript{*}\,Corresponding author: Zhipeng Wang ({\hypersetup{pdfborder={0 0 0}}\href{mailto:wangzhipeng@tongji.edu.cn}{wangzhipeng@tongji.edu.cn}})}}

\IEEEoverridecommandlockouts
\IEEEaftertitletext{%
  \vspace*{-12pt}%
  \begin{minipage}{\textwidth}
    \centering
    \includegraphics[width=0.855\linewidth]{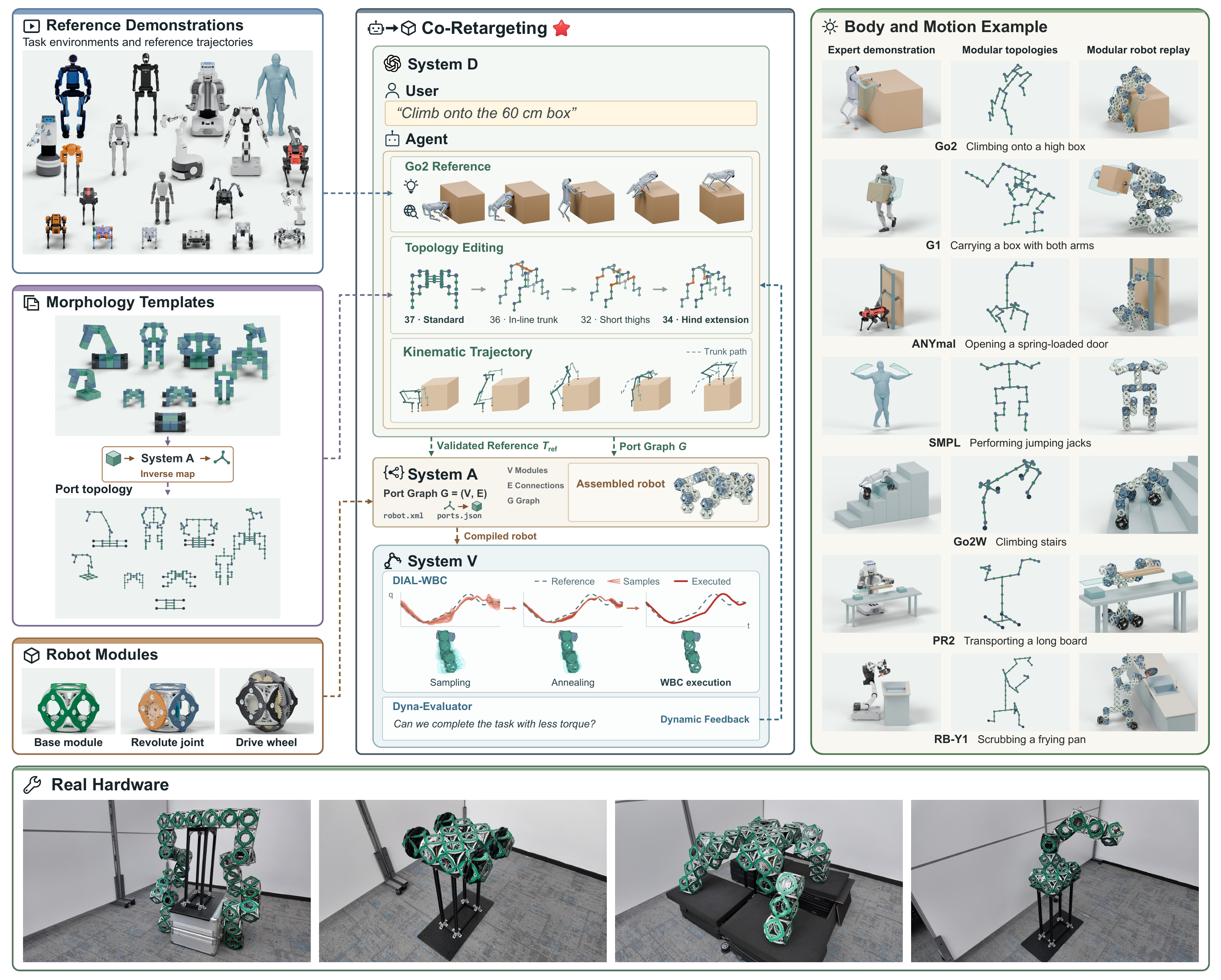}\par
    \captionof{figure}[Co-retargeting body and motion for modular robots from cross-morphology expert demonstrations]{Co-retargeting body and motion for modular robots from cross-morphology expert demonstrations.
      \textbf{System D (Design).} The agent selects a starting template based on the required contacts and their order in the demonstration. It edits the port graph of template to obtain $G$ while planning the corresponding reference trajectory $\mathcal{T}_{\mathrm{ref}}$. Kinematic scoring guides revisions to both.
      \textbf{System A (Assembly).} The port graph serves as an assembly program for the robot body. The forward map encodes a morphology template as a port graph. The inverse map reconstructs the body from the agent's graph and generates the simulation model for System V. The same graph guides physical assembly.
      \textbf{System V (Verification).} A shared whole-body controller, DIAL-WBC, tracks the reference trajectory in physics simulation to test whether the configuration can execute the motion. The dynamics scorer returns torque and contact diagnostics to System D, guiding the agent toward configurations and motions that require less torque.}
    \label{fig:system-pipeline}
  \end{minipage}\par
}
\maketitle

\begin{abstract}
We present a new co-retargeting framework that uses cross-morphology expert demonstrations to jointly design the configuration and motion of a modular robot. Given a task scene, an agent infers the required contacts and their order from the demonstration. It uses these requirements to select a starting configuration from a library of hand-designed templates. The agent then edits a port graph to choose modules and specify their connections while planning a reference trajectory. Kinematic scoring guides revisions to both the graph and the trajectory. The framework compiles the graph into a simulation model. A shared controller tracks the reference trajectory to test whether the configuration can execute the motion. The agent uses feedback from this test to refine the design. For skills with compatible constraints, we study how to reuse and combine parts of single-task configurations so that one fixed body can support multiple skills. When geometric or physical requirements conflict across task stages, we study how to plan a sequence of configurations using the same modules and determine when to reconfigure.
\end{abstract}

\IEEEpeerreviewmaketitle

\twocolumn[{%
  \begin{minipage}{\textwidth}
    \centering
    \includegraphics[width=\textwidth]{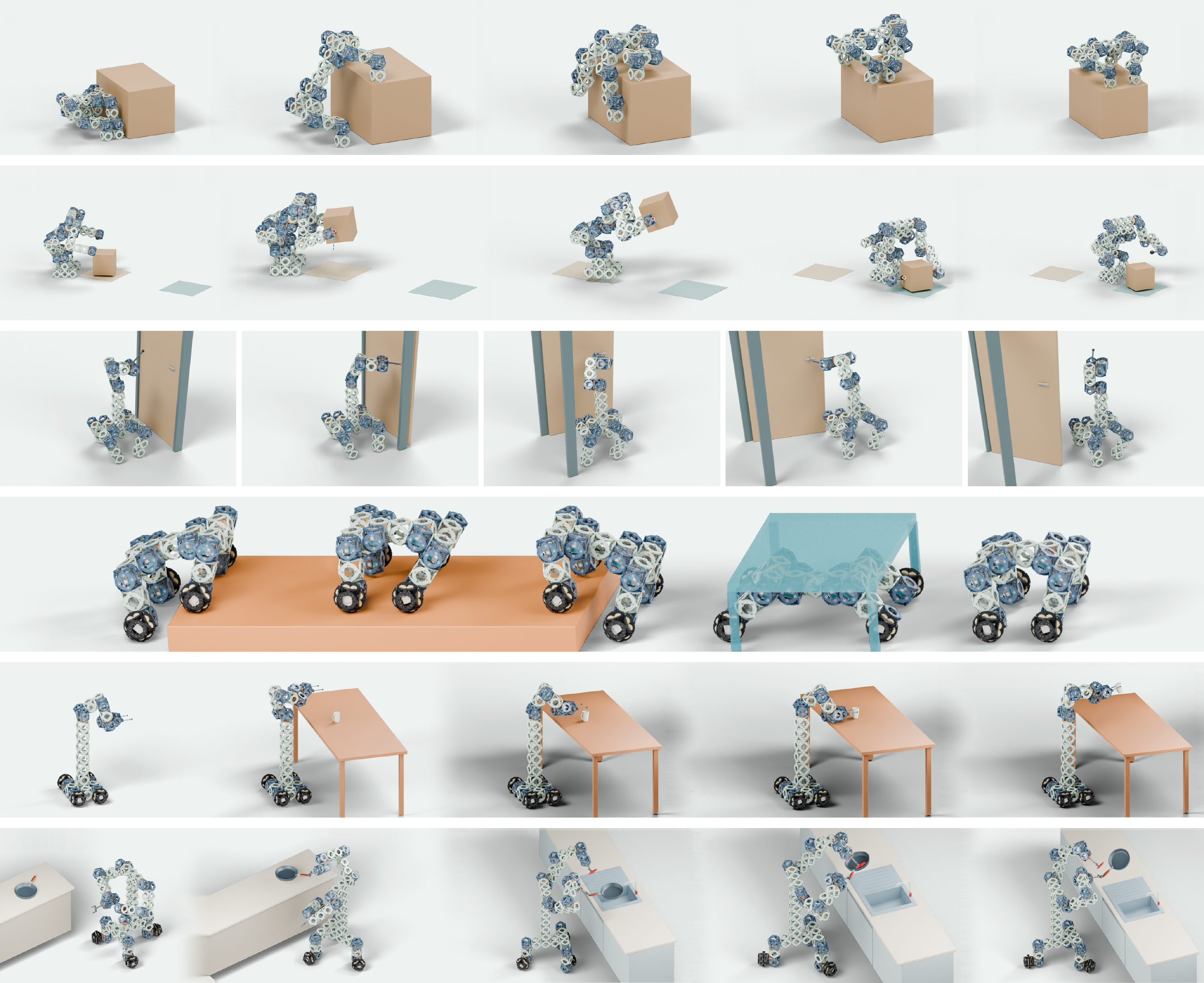}
    \captionof{figure}{Keyframes from six modular robot replays. From top to bottom, the robot climbs onto a box, carries a box with both arms, pushes open a spring-loaded door, crosses a step and passes under a low obstacle, picks up a cup from a table, and scrubs a frying pan. Each row shows five frames in chronological order from left to right.}
    \label{fig:replay-keyframes}
  \end{minipage}%
}]

\section{Problem Statement and Hypotheses}
Embodied AI typically assumes a fixed body configuration and relies on high-level reasoning (System 2), motion policies (System 1), and low-level whole-body control (System 0) to adapt to different tasks and environments~\cite{brohan2023rt1}.
Modular reconfigurable robots (MRRs) use standardized modules that can be combined and reconnected at their ports~\cite{liang2026ondemand}.
This makes body topology a design variable that can be adjusted to suit the task~\cite{zhao2024snail}.

In lattice-based MRRs, modules are arranged on a regular grid and connected to form the robot body~\cite{jing2016endtoend,daudelin2018perception}.
In external assembly, transport and fastening robots can work together to build lattice structures. The module interfaces provide both structural and electrical connections~\cite{gregg2024ultralight,meng2026cubot}.
For heterogeneous lattice MRRs, a hierarchical planner can generate an assembly sequence and transport trajectories from a target configuration~\cite{meng2026morphogenetic,hall2020subtraction}.
The main challenge for MRRs is upstream design. Across diverse multi-contact tasks, it remains difficult to automate the choice of module configurations, motion trajectories, and reconfiguration times. The resulting hardware and software must also be validated together in high-fidelity physics simulation~\cite{liang2026ondemand}.

We ask three questions.
\begin{enumerate}
  \item For a single multi-contact task, how can we automatically design and optimize the module configuration and motion to approach the performance of a dedicated fixed-configuration robot?
  \item When a composite task combines multiple heterogeneous skills with compatible constraints, how can we design one fixed configuration that meets both reachability and contact constraints across stages?
  \item In a multistage task with mutually exclusive physical or geometric constraints across stages, how can we determine the configuration sequence, motions, and reconfiguration times while conserving the module inventory?
\end{enumerate}

Research in robotics, computer graphics, and foundation models has made progress on these three questions.
One approach combines graph grammars with heuristic search to generate robot configurations for different terrains.
It models the torso and limb links as capsules and evaluates locomotion in simulation on individual terrain types and combinations of terrains~\cite{zhao2020robogrammar}.
Another approach jointly encodes body structure, motion states, and control inputs to generate whole-robot design parameters directly from a reference trajectory.
Its experiments used a separately trained model for each of three body design spaces~\cite{ha2026transformer}.
Motion retargeting methods can transfer demonstrations across morphologies.
They assume a fixed target configuration and cannot resolve reachability or contact conflicts. Even so, their techniques for aligning demonstrations and tracking motion under physical constraints remain useful~\cite{muller2026reactor}.
Foundation models can perform zero-shot spatial reasoning in navigation and work with existing control policies in manipulation~\cite{galbot2026astra}.
Given a text description, a foundation model can use physical stability checks to generate a buildable static brick structure~\cite{pun2025brickgpt}.

Building on this work, we propose three hypotheses.
\begin{enumerate}
  \item An agent can automatically co-retarget a single-task demonstration from a conventional robot to an MRR by jointly designing a discrete module topology and a corresponding kinematic trajectory.
  \item When a task combines skills with compatible constraints, an agent can draw on single-task experience to design one fixed configuration. It does so by pruning and combining functional subgraphs from single-task configurations.
  \item An agent can identify conflicting geometric or physical requirements across task stages. It can plan a sequence of configurations and decide when to switch. Each switch rewires the topology graph while keeping the module inventory fixed.
\end{enumerate}

\section{Methods}
\label{sec:method}

\subsection{Overview of the Three-Layer Co-Design Framework}

Body configuration, motion planning, and dynamics control are tightly coupled in MRR co-design.
System D (Design) jointly designs the body configuration and kinematic reference trajectory and uses kinematic scores to revise both. System V (Verification) tests feasibility in dynamics simulation and returns torque and contact diagnostics. System A (Assembly) represents module connections as a port graph and compiles the graph into a simulation model.
We use two scorers to close the loop, one for kinematics and one for dynamics (Fig.~\ref{fig:system-pipeline}).

We use the term Low-Agent for open-source foundation models with weaker spatial and physical reasoning, such as DeepSeek and GLM.
The \textbf{kinematic scorer} helps these models revise infeasible designs until they find a feasible solution.
We use the term High-Agent for closed-source frontier models, such as Astra and Sol, that already generate designs reliably.
Once a configuration passes dynamics validation, the \textbf{dynamics scorer} provides torque feedback that guides these models toward configurations and motions that require less torque.
We describe upstream design reasoning (System D), cross-morphology dynamics control and evaluation (System V), and the programmable representation of hardware topology (System A), in that order.

\subsection{Design of Configurations and Reference Trajectories}

To reduce search cost and preserve the intent of the demonstration, System D jointly designs the configuration and reference motion in kinematic space. System V then tracks the motion under full dynamics.

The agent receives a task scene, a reference library of hand-designed configurations, and cross-morphology reference demonstrations.
From the reference trajectory, the agent extracts initial and goal states of the task, the objects to contact, and the partial order of contacts.
Using these contact requirements, the agent selects a starting configuration from the template library. It edits the port graph of template to choose modules and specify their connections, yielding a candidate configuration $G$. At the same time, it plans the corresponding reference trajectory $\mathcal{T}_{\mathrm{ref}}$.
Here, $\mathcal{T}_{\mathrm{ref}}$ encodes the intended task for the target configuration. It is not a control command sent directly to the motors.
For multi-skill composite tasks (H2) and multistage tasks with conflicting constraints (H3), the agent also reads validated single-task subconfigurations and records of prior experience.
This allows it to reuse effective local topologies or plan when to reconfigure.

During kinematic planning, Low-Agent models can generate trajectories with interpenetration, dragging along the ground, or forces applied without contact.
To detect these problems, the \textbf{kinematic scorer for physical consistency} in System D independently reconstructs the rigid-body model from the configuration plan, checks the port list, and evaluates each candidate trajectory at two levels.

\textbf{High-level task alignment} uses dynamic time alignment to assess how far passive objects translate and rotate. It also evaluates target contact coverage, the partial order of contact events, and the geometric consistency of body and end-effector paths.
\textbf{The low-level physical consistency gate} checks for self-collisions between non-mating parts, penetration into the environment, causal consistency of passive-object motion, and abrupt single-step changes.
Using only the trajectory, mass and inertia, and contact geometry, the scorer computes tangential slip speed at support contacts and the deviation of center-of-mass acceleration from free fall during flight.
For coplanar contacts, it measures how far the center of pressure lies outside the support polygon. For passive objects, it computes the residual net force and torque under friction cone constraints.
For persistent, severe violations, the scorer applies a continuous gate and caps the total score. Low-Agent models can use the reported violations to revise the trajectory over successive iterations until they find a feasible solution, at low computational cost.

\subsection{Verification of Dynamic Feasibility}

Once $(G, \mathcal{T}_{\mathrm{ref}})$ passes kinematic validation, System V tests whether the robot can execute the motion in a dynamics simulation.
It compiles the candidate configuration and the original task scene into a single MuJoCo model with full dynamics.
Different ways of executing the same task can require substantially different joint torques.
Customizing a controller for each configuration makes it difficult to tell whether the configuration or the control technique determines task success.
System V therefore uses a \textbf{single configuration-independent dynamics tracking controller (DIAL-WBC)} to decouple configuration from control.
The controller reads the reference generalized states, desired support contacts, and required reaction forces from passive objects directly from $(G, \mathcal{T}_{\mathrm{ref}})$.
It solves the tracking problem at two levels.
\begin{itemize}
  \item \textbf{Upper-level residual-sampling predictive control (DIAL-MPC)}~\cite{xue2025dialmpc}
  \item \textbf{Lower-level whole-body quadratic programming (WBC-QP)}~\cite{kim2020wholebody}
\end{itemize}

Each change to the configuration or reference motion changes the dynamics. Training a new reinforcement learning policy from scratch after each change would take too much time and computation.
The configurations assembled by System A are all standard articulated robots.
DIAL-WBC can adapt to each candidate configuration by refining the kinematic trajectory from System D in joint space through sampling and denoising.
This makes DIAL-WBC suitable as a common controller for evaluation.

The standard module dimensions of an MRR impose a fixed upper limit on joint motor torque and preclude the use of load-specific high-torque actuators of the kind used in dedicated robots.
Changes to the configuration and motion also directly affect the torque required for the task.
We therefore introduce a \textbf{dynamics scorer} that runs DIAL-WBC over a common sequence of torque limits.
The scorer reports feasibility, the lowest feasible torque limit, and the bottleneck joints to System D.
System D uses this feedback to refine the configuration topology and reference trajectory together and search for co-designs that require less torque.

Conventional embodied AI systems rely on execution policies for rapid responses.
Here, System V checks dynamic feasibility and provides feedback to guide design revisions.
In future work, System D could learn dynamics priors from this feedback and directly generate dynamically feasible designs that require less torque.

\subsection{Assembly by Programming Port Graphs}

System A represents the physical assembly of an MRR as an attributed port-connection tree rooted at a base module,
\begin{equation}
  G = (V, E).
  \label{eq:topology-graph}
\end{equation}
Each node $v \in V$ represents a standard physical module.
It carries a discrete type label $\tau(v) \in \{\texttt{block},\allowbreak \texttt{joint},\allowbreak \texttt{wheel},\allowbreak \texttt{pad\_rod},\allowbreak \texttt{gripper}\}$ and the corresponding fixed physical parameters.
Each directed edge $e = (u, p_u, v, p_v, \phi_e) \in E$ specifies that a free port $p_u$ on parent module $u$ is rigidly locked to port $p_v$ on child module $v$ at a discrete twist angle $\phi_e$.
Every valid topology must use each port for at most one connection, align with the discrete grid, and start without self-collisions.
A deterministic builder compiles each valid topology into a common physics description file (\texttt{robot.xml}) and a port list (\texttt{ports.json}).

This graph representation makes the hardware programmable in System A.
It discretizes a high-dimensional, continuous mechanical structure into a program representation that the agent can easily read and write.
The agent can add or remove elements and make local edits.
This ensures that each generated configuration corresponds to a physical assembly.
For tasks with constraints across multiple stages, the graph also lets the agent represent configuration reuse and plan reconfiguration autonomously.
The fixed module inventory $\{N_c\}$ imposes the constraint
\begin{equation}
  \sum_{v \in V^{(k)}} \mathbb{I}[\tau(v) = c] \le N_c, \quad \forall c,\; \forall k
  \label{eq:inventory-conservation}
\end{equation}
Under this constraint, the agent can design one configuration for multiple skills (H2) by pruning redundant structures and combining subgraphs with complementary functions in a single graph $G$.
In multistage reconfiguration (H3), rewiring the graph edges changes configuration $G^{(k)}$ into $G^{(k+1)}$. The switch takes place when the robot is at rest with stable support and sufficient clearance. An external transport robot disassembles and reassembles the modules to reconnect the ports~\cite{meng2026morphogenetic,meng2026cubot}.
Once the final low-torque configuration and reference trajectory are set, the physical robot can use a downstream learned policy. One option is Mimic-style tracking with domain randomization~\cite{liao2026beyondmimic,liao2026supermimic} to improve robustness to disturbances and support low-latency online execution.

\section{Experiments}

\noindent\textbf{Single-task co-retargeting and ablation of the kinematic stage (H1).}
We tested H1 on 20 representative multi-contact tasks (Fig.~\ref{fig:replay-keyframes} shows selected replays).
Each model had up to five submissions per task. Without feedback from the kinematic scorer, both High-Agent models designed configurations that passed dynamics validation on all 20 tasks.
Low-Agent passed five kinematic tests and three dynamics tests. With feedback from both scorers, it passed 11 dynamics tests. Most failures stemmed from misjudging the physical constraints on task objects.
Under the same budget, success rates fell sharply when the models skipped kinematic design and optimized dynamics directly (Table~\ref{tab:high-model-ablation}). This supports separating kinematic design from dynamics optimization.

\noindent\textbf{Joint optimization of configuration and motion under torque limits.}
On the same 60\,cm platform, the agent used torque feedback to adjust both the robot's configuration and its climbing motion (Fig.~\ref{fig:torque-codesign}).
With a joint torque limit of 50\,N$\cdot$m, the robot jumped onto the platform. At 30\,N$\cdot$m, it took a dynamic step. At 20\,N$\cdot$m, it climbed step by step.
At 10\,N$\cdot$m, the robot used the box edge for support and kept its body low during the transition.
By adapting its configuration and motion, the robot completed the same climb under tighter torque limits.

\noindent\textbf{One fixed configuration for compatible skills (H2).}
We tested H2 on a task that combined stair climbing and two-arm box transport (Fig.~\ref{fig:fixed-composition}).
Using the single-task designs as references, the agent kept the stair-climbing chassis and pruned the redundant lower limbs from the box-handling design. It added both arms and their support mast to the same topology tree.
The resulting fixed configuration completed both tasks in sequence under a joint torque limit of 20\,N$\cdot$m.

\noindent\textbf{Reconfiguration with a fixed inventory under conflicting stage constraints (H3).}
To test H3, we added a narrow spring-loaded door before the stair-climbing and box-transport stages (Fig.~\ref{fig:inventory-reconfiguration}).
The chassis that provided stable support on the stairs was too wide for the doorway. Using the same 42 modules, the agent planned two topologies and selected when to switch between them.
With its arms folded, the narrow robot pushed the door open and passed through. It stopped beyond the doorway, where external reassembly reconnected the modules to form a wide chassis.
The states of the environment and the robot body remained continuous across the switch. The robot then climbed the stairs and carried the box.

\begin{table}[htbp]
  \centering
  \caption{}
  \label{tab:high-model-ablation}
  \setlength{\tabcolsep}{5pt}
  \begin{tabular}{llc}
    \toprule
    Model & Design pipeline & Dynamics successes \\
    \midrule
    Astra & Direct dynamics          & 7/20  \\
          & Kinematics then dynamics & 20/20 \\
    \midrule
    Sol   & Direct dynamics          & 8/20  \\
          & Kinematics then dynamics & 20/20 \\
    \bottomrule
  \end{tabular}
\end{table}

\medskip
\noindent
\begin{minipage}{\columnwidth}
  \centering
  \includegraphics[width=\linewidth]{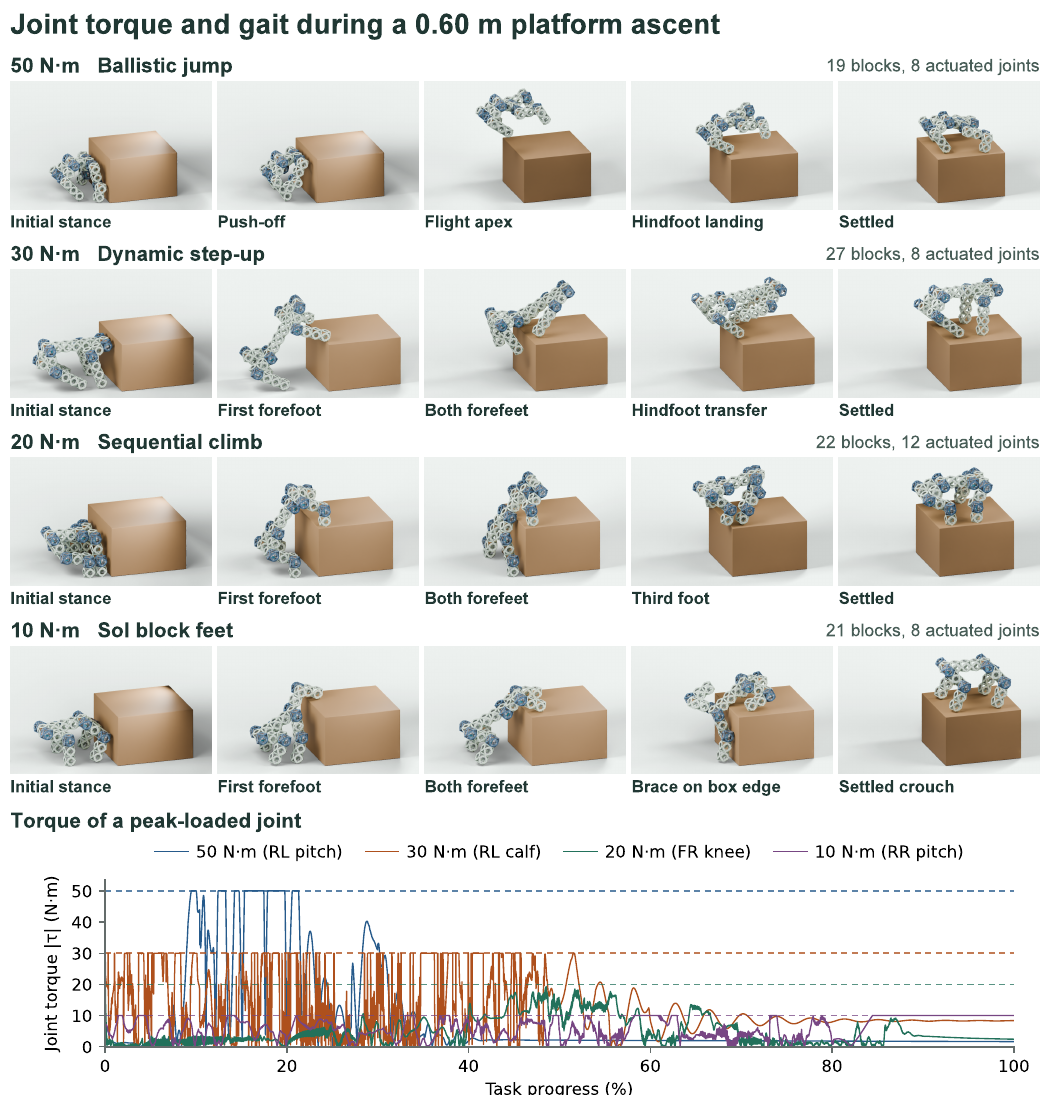}\par
  \captionof{figure}{Quadruped configurations, keyframes, and measured joint torques for ascent onto the same 60\,cm platform under four joint torque limits.}
  \label{fig:torque-codesign}
\end{minipage}

\medskip
\noindent
\begin{minipage}{\columnwidth}
  \centering
  \includegraphics[width=\linewidth]{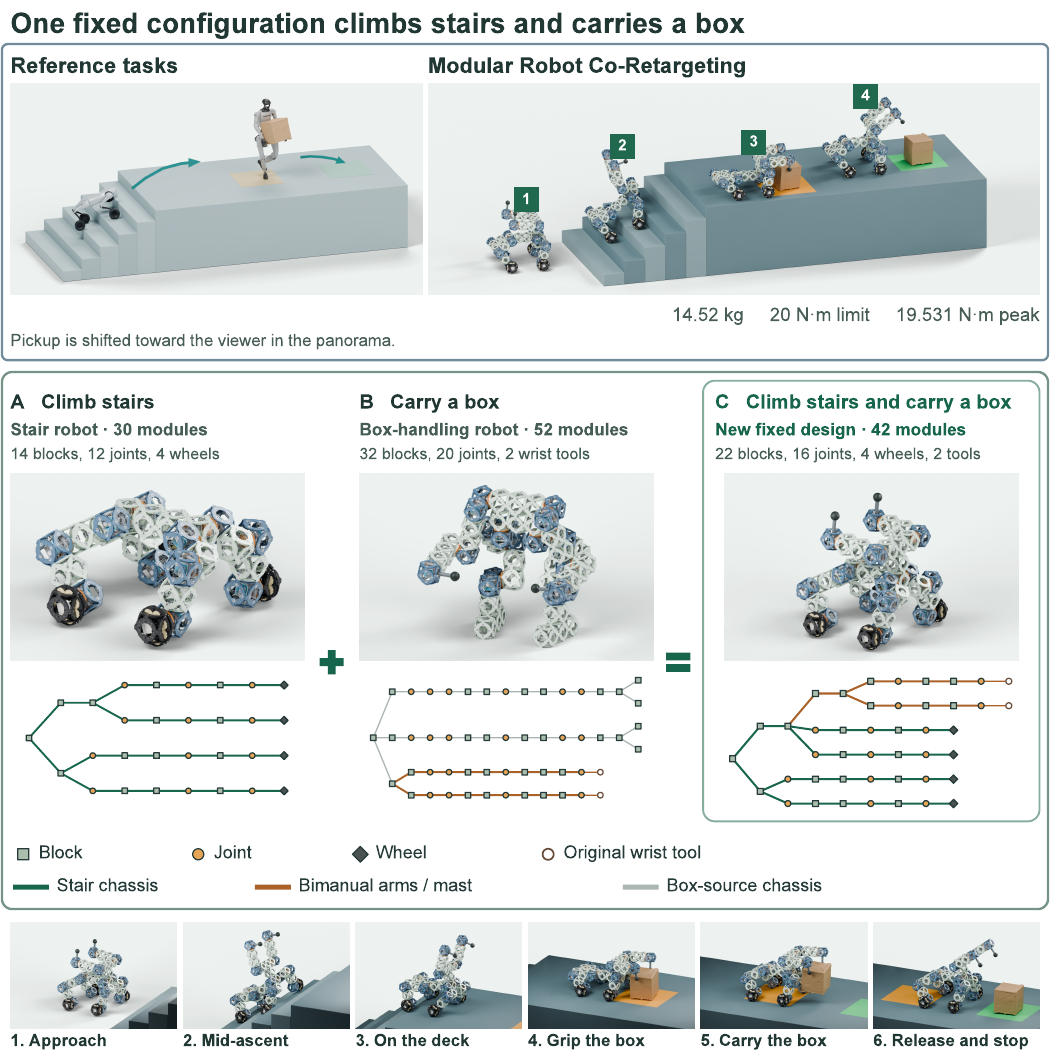}\par
  \captionof{figure}{Reference tasks and dynamics replay for stair climbing and box transport, with the fixed 42-module configuration and module topology.}
  \label{fig:fixed-composition}
\end{minipage}

\medskip
\vfill % Align the last figure with the bottom of the opposite column.
\noindent
\begin{minipage}{\columnwidth}
  \centering
  \includegraphics[width=\linewidth]{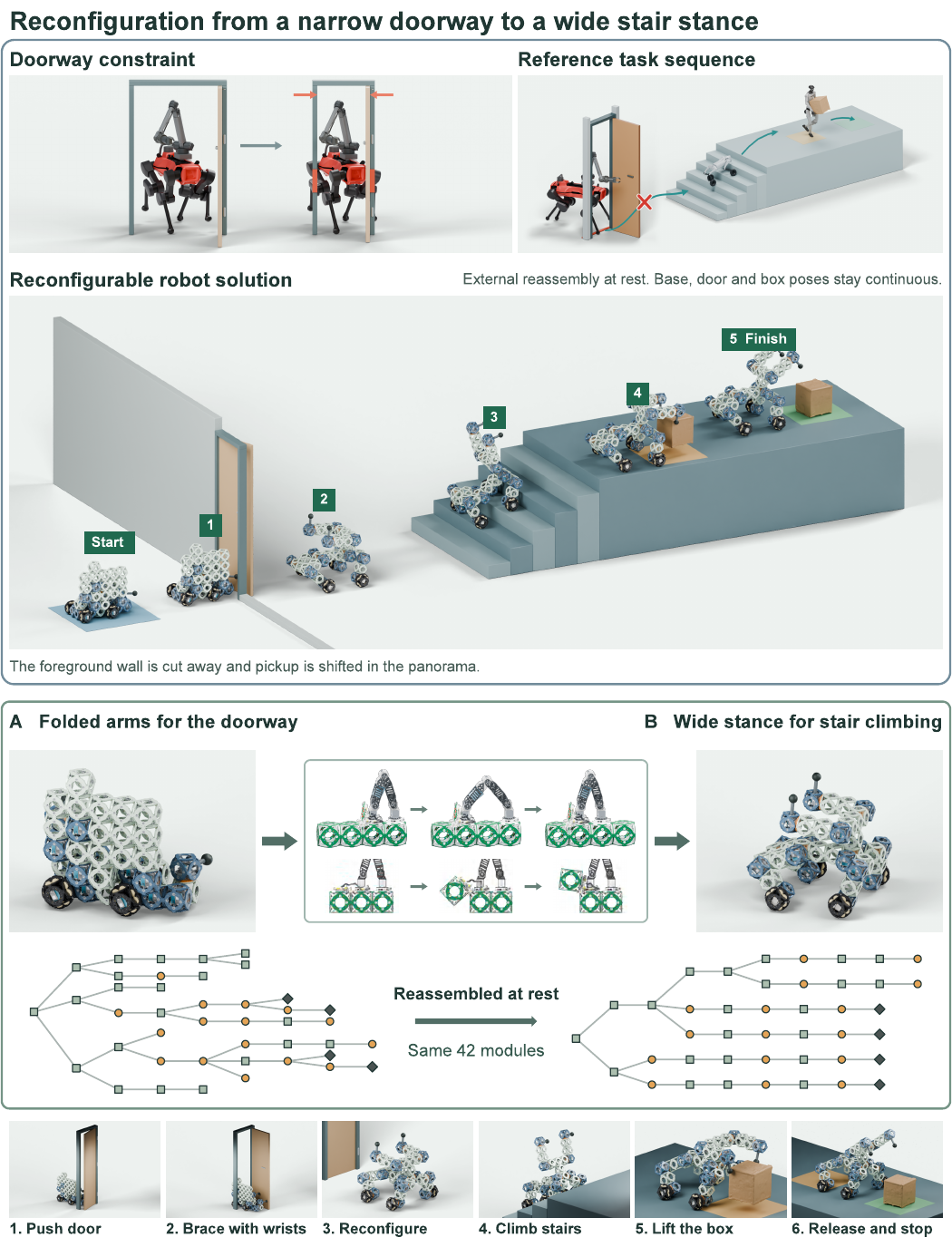}\par
  \captionof{figure}{The doorway constraint and reference task sequence, with the inventory-conserving reconfiguration replay and both module topologies.}
  \label{fig:inventory-reconfiguration}
\end{minipage}

\clearpage
\bibliographystyle{plainnat}
\bibliography{references}

\end{document}